\documentclass[conference]{IEEEtran}
\usepackage[T1]{fontenc}
\usepackage{times}
\usepackage{microtype}
\usepackage{balance}
\usepackage[numbers,sort]{natbib}
\usepackage{amsmath,graphicx,booktabs,capt-of,xcolor}
\definecolor{ink}{HTML}{283D71}
\usepackage[colorlinks=true,linkcolor=ink,citecolor=ink,urlcolor=ink,
  pdftitle={Old Ideas, New Authors: Agent-Tuned Grasp Programs Rival Learned Models},
  pdfauthor={Srinivas Kantha Reddy, Avinash Siravuru, Karthik Desingh},
  pdfsubject={Grasp candidate generation from object point clouds}]{hyperref}
\newcommand{\lead}[1]{\par\noindent\textbf{#1.}\enspace\ignorespaces}
\newcommand{\app}[1]{Appendix~\ref{app:#1}}
\newcommand{\diff}[2]{$#1 \pm #2$}

\newcommand{\doi}[1]{\href{https://doi.org/#1}{doi: \nolinkurl{#1}}}
\begin{document}

\title{Old Ideas, New Authors:\\ Agent-Tuned Grasp Programs Rival Learned Models}
\author{\IEEEauthorblockN{Srinivas Kantha Reddy$^{1}$\qquad Avinash Siravuru$^{2}$\qquad Karthik Desingh$^{1}$}
\IEEEauthorblockA{$^{1}$University of Minnesota Twin Cities \qquad $^{2}$Independent Researcher\\
\url{https://rpm-lab-umn.github.io/graspprog/}}}

\makeatletter
\long\def\@IEEEaftertitletext{%
\begin{center}
\includegraphics[width=\textwidth]{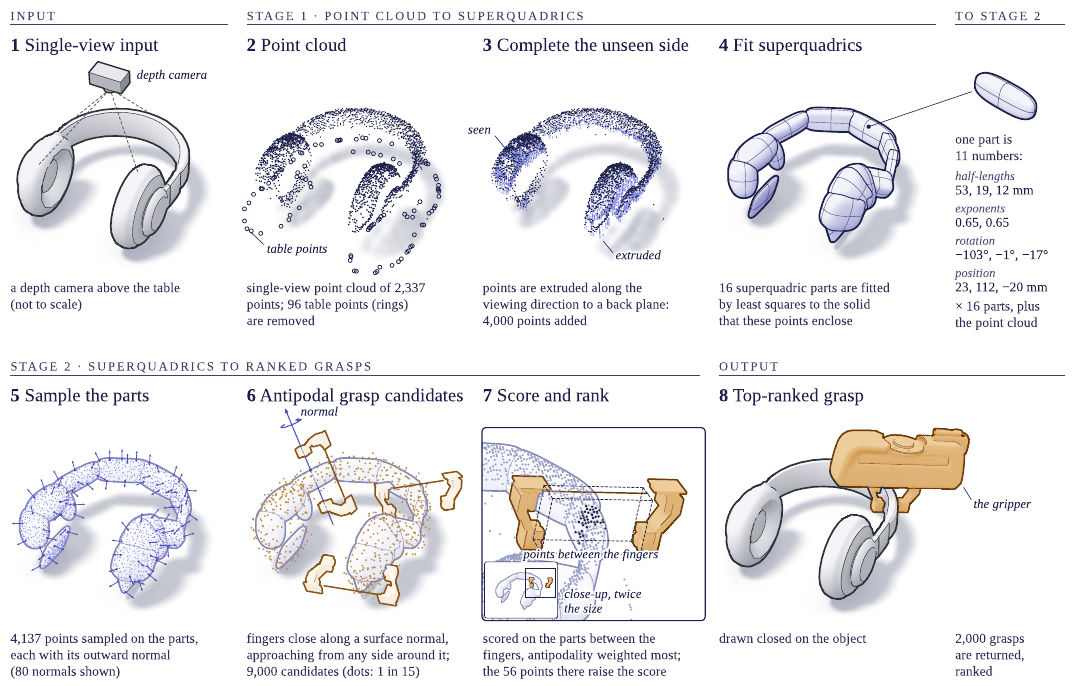}
\captionof{figure}{\textbf{GraspProg turns a single-view point cloud into ranked grasp candidates without a neural
network.} \emph{Stage~1 (top):} table points are removed from the point cloud, the unseen side is completed by
extruding the points along the camera's viewing direction, and superquadric parts are fitted to the resulting solid.
\emph{Stage~2 (bottom):} antipodal grasp candidates are sampled on the surfaces of the parts and ranked by a score
computed mostly from the parts' geometry; the point cloud only adjusts the score. All values in the figure come from one run of
GraspProg on one validation object.}
\label{fig:program}
\end{center}}
\makeatother
\maketitle
\thispagestyle{plain}

\raggedbottom
\begin{abstract}
Grasp candidate generation by geometry-based methods, which decompose an object into primitive shapes and sample
grasps on them, has been replaced by learning-based methods that take a raw point cloud and output grasp candidates.
We ask whether this replacement reflects a lack of merit in geometry-based methods or a lack of engineering effort, an
effort whose cost coding agents now change. We treat heuristic code as the search space and a coding agent as the
optimizer. The agent wrote a grasp program, GraspProg, that fits superquadric parts to an object point cloud and ranks
antipodal grasps on them. GraspProg has no neural network, has about 140 tuned parameters, and can be read and edited
by a person. GraspProg matches or exceeds GraspGen, the learned state of the art. On GraspGen's
own validation objects, it is ahead on complete object point clouds and level on single-view point clouds. On ACRONYM,
which neither method was trained or tuned on, GraspProg is ahead on both. In simulated fetching from clutter
(FetchBench), it succeeds in 58.0\% of tasks against 53.4\%. On a real robot (25 placements), GraspProg and GraspGen-X are level. Probing GraspGen shows two behaviours that its average score hides: its
feasible grasps stop about 0.35~m from the object's centre, and its best grasps on symmetric objects lean to a side set
by the input's orientation. We test the same question on a second task, superquadric decomposition of objects, against
SuperFlex, the learned state of the art: the agent-written program, SuperQProg, decomposes more accurately (IoU 0.843 against
0.718). Our results show that agent-written programs are now a strong baseline that learned methods must beat.
\end{abstract}
\clearpage
\flushbottom

\section{Introduction}
\label{sec:intro}

Six-degree-of-freedom grasp pose estimation from point clouds is now led by learned
models~\cite{newbury2023review, murali2026graspgen}. Since learned methods overtook geometry-based ones, which describe an object by a few
primitive shapes and place grasps on them~\cite{miller2003primitives, wu2023hidden, tu2025superqgrasp}, new methods have
been compared mainly with other learned methods; GraspGen, the current state of the art, is compared only with learned
models~\cite{murali2026graspgen}. We suspect that geometry-based methods were limited less by their ideas than by the effort of building, testing and tuning them by hand.

Coding agents now reduce this cost: they write, run and refine robot
programs~\cite{liang2023cap, merler2026codingtamp}, and programs written by agents have begun to rival hand-engineered
robot planners~\cite{merler2026codingtamp} and learned vision-language-action
policies~\cite{jiang2026pixelcode}. We therefore
ask: \emph{how far does geometry-based grasp candidate generation go when a coding agent searches the space of its heuristics, measured against the learned state of the
art?}

We gave a coding agent the outline of a classical
geometry-based pipeline (decompose the object into superquadric parts, then place antipodal grasps on them), the format
of the input and output, and a score that compares the returned grasps with labelled successful grasps. The agent wrote
the code and tuned it. The result, GraspProg, takes an object point cloud and returns ranked grasp candidates
(Fig.~\ref{fig:program}). GraspProg has no neural network, but its heuristics and parameters were chosen on data. In this sense the coding agent searches
the space of heuristic programs much as gradient descent searches the weights of a network. What differs is the result:
about 140 tuned parameters in 1,075 lines of code that a person can read. Why GraspProg chose a grasp
can be traced, and its behaviour can be changed by editing a line: to run it on our robot's Robotiq 2F-85 gripper, we
changed the gripper's dimensions and one rule, without relabelling data or retraining. For a robot that must act on a
grasp, and for a person who must check that grasp first, this interpretability matters.

Geometry-based grasping rests on a second
problem, decomposing an object into primitive shapes, where learned methods have likewise replaced optimisation-based
ones; we therefore also test an agent-written decomposition program, SuperQProg, against SuperFlex~\cite{tavernini2026superflex},
the learned state of the art. We compare both programs with the learned state of the art on the same point clouds to
test three hypotheses:
\begin{itemize}
\item[\textbf{H1}] Geometry-based grasping fell behind for lack of engineering effort, not for lack of merit: a program written and
tuned by a coding agent matches the learned state of the art. We test this hypothesis against
GraspGen~\cite{murali2026graspgen} on its own validation objects.
We also test it on the decomposition task.
\item[\textbf{H2}] A small, readable program
transfers out of distribution at least as well as a large learned model. We test this
hypothesis on ACRONYM~\cite{eppner2021acronym} and FetchBench~\cite{han2025fetchbench}, whose objects neither method was trained or tuned on, and on a real robot against GraspGen-X~\cite{han2026graspgenx}.
\item[\textbf{H3}] Probing a learned model by systematically changing its input reveals structured failures that its
average score hides and that a geometry-based program largely avoids. We test this hypothesis on GraspGen and GraspProg by scaling objects up and by rotating the input point cloud.
\end{itemize}
Section~\ref{sec:experiments} tests the three hypotheses. Section~\ref{sec:discussion} examines what the tests establish. Together they make the case that agent-written programs are a strong baseline that learned methods must beat.

\section{Related Work}
\label{sec:related}

\textbf{Geometry-based grasp generation.} Geometry-based methods derive grasps from a model of the
object's shape~\cite{bohg2014survey}. For a two-finger gripper, one can search for a pair of antipodal
contacts at which the fingers can exert opposing forces along the line joining them~\cite{chen1993antipodal}.
Describing the object by a few primitive shapes narrows the search. Miller et al.~\cite{miller2003primitives}
generated starting poses from boxes, cylinders, spheres and cones. Goldfeder et al.~\cite{goldfeder2007decomposition}
used a tree of superquadrics to select regions of the object on which to sample grasps, then tested
the grasps in the GraspIt! simulator~\cite{miller2004graspit}. Later methods fitted superquadrics
directly to the observed points, either to grasp an object represented by a single
part~\cite{vezzani2017grasping} or to grasp unfamiliar objects in clutter~\cite{makhal2018grasping}.
For larger objects, SuperQ-GRASP~\cite{tu2025superqgrasp} reconstructs a mesh from multiple views
and maps precomputed grasps to its superquadric parts.
Closest to our work, Wu et al.~\cite{wu2023hidden} recover superquadrics in a point cloud from two
depth cameras, place antipodal grasps along their axes and choose one by a hand-set score.
GraspProg follows the same pipeline but differs in four ways: it fills the whole object with parts,
samples candidates anywhere on the object's surface, ranks them by a score tuned on labelled objects,
and needs only a single view.

\textbf{Learning-based grasp generation.} A learned model can generate candidates, evaluate them,
or do both. SuperGrasp~\cite{xiao2026supergrasp} matches a single view to a library of primitives
using superquadric parameters, then uses a network to evaluate and refine the retrieved grasps.
In 6-DOF GraspNet~\cite{mousavian2019graspnet}, a generative model samples the grasps and a learned
evaluator refines them. Contact-GraspNet~\cite{sundermeyer2021contactgraspnet} predicts grasps
from a depth image of a whole scene. AnyGrasp~\cite{fang2023anygrasp} also tracks grasps across
successive observations. Simulation makes it possible to label grasps on thousands of objects,
as in ACRONYM~\cite{eppner2021acronym}. GraspGen~\cite{murali2026graspgen}, the current state of
the art, pairs a diffusion-based grasp generator with a discriminator that scores the generated grasps.
GraspGen-X~\cite{han2026graspgenx} extends it to other grippers.

\textbf{Decomposing shapes into primitives.} Superquadrics~\cite{barr1981superquadrics} describe parts
with closed-form surfaces. Solina and Bajcsy~\cite{solina1990recovery} fitted them to range data by
least squares, allowing tapering and bending. Later work made the fit robust to noise and
outliers~\cite{liu2022ems}. Fitting several parts also requires deciding where one part ends and
another begins. Marching-Primitives~\cite{liu2023marching} finds connected regions at successive
levels of a signed distance field and fits a primitive to each region. Learned methods predict
assemblies of cuboids~\cite{tulsiani2017abstractions} or
superquadrics~\cite{paschalidou2019superquadrics, fedele2025superdec}.
SuperFlex~\cite{tavernini2026superflex}, the current state of the art, predicts superquadrics that
may be tapered and bent.

\textbf{Coding agents in robotics.} Language models can write robot programs from instructions at
run time~\cite{liang2023cap} or command a manipulator directly as the task unfolds~\cite{bagherieh2026amp}.
A coding agent can also develop a program offline and leave the robot to run it on new inputs.
Agents have written task and motion planners~\cite{merler2026codingtamp}, developed manipulation
skills by testing and revising code in simulation~\cite{bai2026compileonce}, and turned successful
sequences of actions on a robot into reusable programs~\cite{huang2026rax}.
In Late Autumn~\cite{tang2026lateautumn}, agents specialised a multi-robot planner for a warehouse
by testing how each edit affected throughput in simulation.
Pixel Code Policy~\cite{jiang2026pixelcode} uses demonstrations to develop visuomotor programs
that outperform a fine-tuned vision-language-action model on manipulation tasks.

An agent that writes a manipulation policy can still rely on a learned grasp generator.
For example, a policy written by RHO~\cite{elmaaroufi2026rho} calls Contact-GraspNet,
and the skill library in GaP~\cite{chen2026gap} includes GraspGen.
To our knowledge, no prior work has a coding agent write the grasp generator itself and compare
it with the learned state of the art on that model's own benchmarks.

\section{Method}
\label{sec:method}

GraspProg receives an object point cloud and returns up to 2,000 grasp candidates, ranked best first
(Fig.~\ref{fig:program}). The point cloud is either complete, sampled from the whole surface, or a single view from one
depth camera; for a single view, GraspProg is also given the camera's position, which a robot knows from calibration. GraspProg works in two stages: Stage~1 fits superquadric parts to the point
cloud, and Stage~2 generates grasp candidates from the parts alone and ranks them, using the point cloud only in the
score. Each candidate specifies the position and orientation of the open gripper relative to the object.
A motion planner can then try the candidates in order until it finds a path the arm can execute.

\subsection{How GraspProg was written}
\label{sec:how}

We fixed the outline of the pipeline, the format of the input and output, and the score; coding agents (Claude
Opus~5.5) wrote and refined the code. The agents had 5,274 objects of GraspGen's Objaverse training
set~\cite{murali2026graspgen, deitke2023objaverse}, with their meshes and labelled grasps. The first instructions specified what passed between the
two stages. Stage~1 had to return a set of superquadrics. Stage~2 had to take these parts and the gripper
description and return scored gripper poses. The agents chose how many parts to use, how to fit them
and where to place the fingers. We judged the parts by the grasps they produced. We supplied no
reference decomposition.

We first developed GraspProg on complete point clouds for a Franka Panda parallel-jaw gripper.
When we extended the task to single views, we allowed Stage~2 to consult the measured point cloud
when scoring a grasp. A part can extend well behind the visible surface. The measured points tell
GraspProg which of the proposed contacts the camera actually saw.

The agents tuned GraspProg on a fixed development set of 400 objects. To test a change, we ran both
versions on about 1,000 other training objects, drawn afresh for each comparison. A performance gain
had to exceed two standard errors of the paired difference. In the final single-view search the gain
could be in the grasp score or in precision among the first ten candidates, subject to limits on losses
on the other measure and on complete point clouds (\app{search}). The agents never saw GraspGen's
validation objects, on which we report.

\subsection{From the point cloud to parts}
\label{sec:parts}

Each part is one superquadric~\cite{barr1981superquadrics, solina1990recovery}: the set of points whose coordinates
$(x, y, z)$ in the part's own frame satisfy
\begin{equation}
F(x,y,z) = \left( \left|\tfrac{x}{a_1}\right|^{2/\epsilon_2} + \left|\tfrac{y}{a_2}\right|^{2/\epsilon_2}
\right)^{\epsilon_2/\epsilon_1} + \left|\tfrac{z}{a_3}\right|^{2/\epsilon_1} \le 1 ,
\label{eq:sq}
\end{equation}
with half-lengths $a_i$ and exponents $\epsilon_1, \epsilon_2 \in [0.1, 1.9]$; with a rotation and a centre, a part is
11 numbers (right of panel~4 in Fig.~\ref{fig:program}). Setting both exponents to one gives an ellipsoid.
Reducing both exponents flattens its faces.

\textbf{Single views: table points and the unseen side} (panels 2--3 in Fig.~\ref{fig:program}). In a single view,
points of the table next to the object's outline can remain in the point cloud. GraspProg fits the table
plane by random sample consensus (RANSAC)~\cite{fischler1981ransac}. It samples triples of points just
behind the outline, tests the resulting planes against the other points and drops points on the
estimated table. GraspProg extrudes the points away from the camera, along the viewing direction, to a common back plane.
It shortens the columns near the outline, where the object is likely to be thinner. In the example in
Fig.~\ref{fig:program}, GraspProg removes 96 of the 2,337 points before estimating the thickness of the
headphone band and ear cups. The plane is used to clean the input. A separate check on the robot
rejects grasps that would strike the table (Section~\ref{sec:robot}).

\textbf{Fitting the parts.} GraspProg places the points in a grid of cells, or voxels, closes small gaps and
flood-fills the grid from the outside; the voxels the fill cannot reach
form the object's solid. Starting from the solid's connected pieces as regions, GraspProg fits one superquadric to each
region by Levenberg--Marquardt, minimising the squared radial distance~\cite{solina1990recovery} from its surface to the
region's observed points. For a point $p=(x,y,z)$ in the part's frame, the signed radial distance is
\begin{equation}
 d(p)=\|p\|\big(1-F(p)^{-\epsilon_1/2}\big).
\label{eq:radial}
\end{equation}
A positive distance indicates material the part misses. A finger planned through that material could
strike the object, so the fit weights outside errors more heavily. The estimated solid supplies a second
constraint. A penalty applies when the part covers exterior cells or misses interior cells. If a region
contains fewer than five measured points, GraspProg also uses the added points for the surface fit.
If the region still has fewer than five points, it uses voxel centres.

If one part spans both ear cups, for example, it can enclose empty space between them. GraspProg counts
empty cells inside the part along with the surface errors when it chooses which region to split.
It applies $k$-means to that region, fits parts to the proposed subdivisions and keeps a split if it
reduces the error enough to justify the extra parts. The process stops when no split qualifies or
when the representation reaches 16 parts.

\begin{figure*}[t]
\centering
\includegraphics[width=\textwidth]{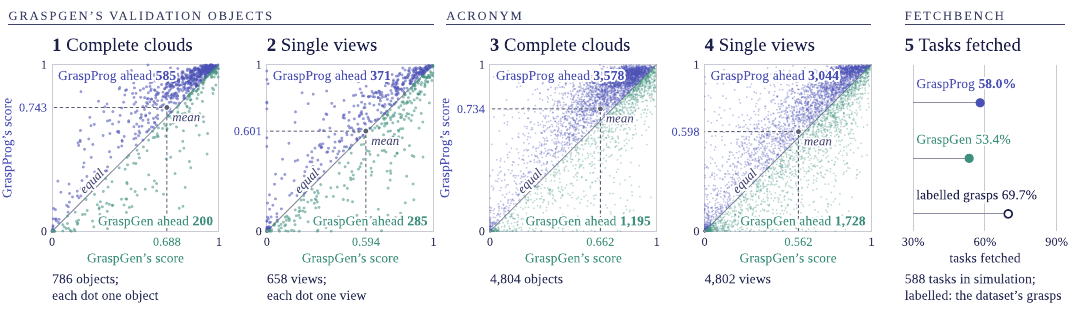}
\caption{\textbf{On GraspGen's validation objects GraspProg is ahead on complete point clouds and level on single views; on ACRONYM and FetchBench it is ahead.} \emph{1--4:} one dot per object, GraspGen's grasp score across and GraspProg's up. \emph{5:} share of
FetchBench tasks in which the object is fetched.}
\label{fig:results}
\end{figure*}

\subsection{From parts to ranked grasp candidates}
\label{sec:poses}

\textbf{Candidates} (panels 5--6 in Fig.~\ref{fig:program}). Points are sampled on the outer surface of the union of the
parts, each with the outward normal of its superquadric from Eq.~(\ref{eq:sq}). At a sampled point the fingers close
along the normal, with approach directions spread around it. A point is used only if it passes an antipodal test: along
the inward normal, the first surface facing the opposite way lies within the gripper's opening.

GraspProg centres the fingers on the intervening material and sets the insertion depth from the median
depth in the labelled grasps. It checks that the sampled surface clears the open hand and that points
lie between the pads. On the headphones, 4,137 surface samples yield 9,000 candidates for scoring.
The fingers can close across the same section of the band from several directions.

\textbf{The score} (panel~7 in Fig.~\ref{fig:program}). The score is a weighted sum. Most of its terms are computed on
the parts between the fingers: how directly the two contact normals face each other (antipodality, the largest geometric weight),
the width of the material, the clearance around the fingers, the size of the two contact patches, the distance from the
object's centre, and the number of other candidates nearby.
GraspProg then checks the measured point cloud. Points near the two expected contacts raise the score.
Points close to the hand lower it. With a single view, GraspProg also penalises candidates whose
fingers would enter space hidden from the camera.

A planner that cannot reach one grasp may also have to reject many nearby grasps. After suppressing
repeats, GraspProg takes the 700 highest-scoring candidates first and favours spatial separation as it
fills the rest of the list (\app{parameters}). Panels~5 and~6 show a subset of the sampled normals and
grasp candidates. Panel~8 shows the first grasp in the ranked list.

\section{Experiments}
\label{sec:experiments}

We compare each program with the state-of-the-art learned model for its task on the same point clouds, using the
authors' released models.

\textbf{The grasp score.} A returned grasp is \emph{good} if the open gripper does not collide with the object,
the closest matching label is successful and the grasp does not repeat an earlier grasp. We consider both successful
and failed labels within 2~cm and $30^\circ$ and choose the closest in position.
\emph{Precision} at $k$ is the share of good grasps among the first $k$. An accurate list could still
cover only a small region of the object. We therefore measure \emph{coverage} at $k$, the share of successful
labelled grasps that have a collision-free grasp among the first $k$ within 2~cm. As in GraspGen, coverage
uses position alone. The score is the area under the precision--coverage curve over the ranked list of up to
2,000 grasps. The comparison also holds under GraspGen's own evaluation code, which counts colliding
grasps towards coverage (\app{score}).

Each difference is given with one standard error of the mean paired difference, computed before rounding.
We pair the two methods on the same object, task or robot placement. We call two methods \emph{level}
when their difference is within two standard errors, and one \emph{ahead} when it is beyond.
A level result leaves differences of either sign plausible. Establishing equivalence would require specifying
how large a difference would matter.

\begin{figure*}[t]
\centering
\includegraphics[width=\textwidth]{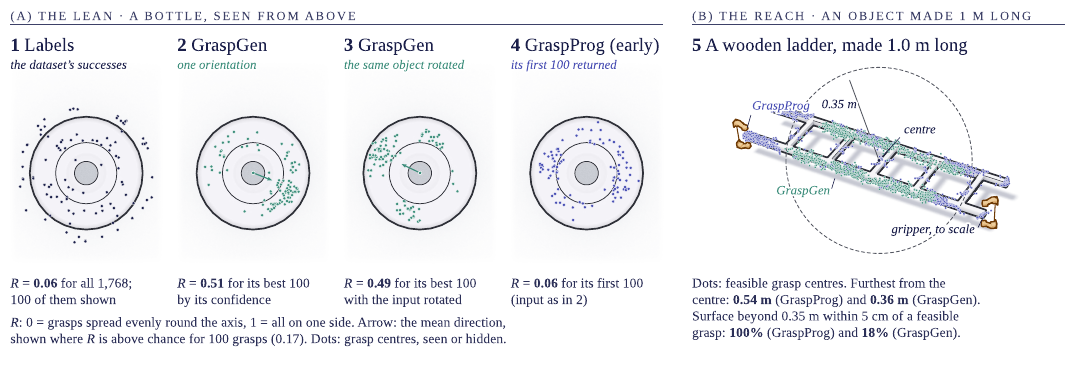}
\caption{\textbf{Probing GraspGen shows two behaviours its average score does not reveal.} \emph{(a)} A bottle seen
from above. GraspGen's 100 best grasps lean to one side (2), and to the opposite side when we rotate the bottle (3).
The dataset's successful grasps (1) and the first 100 from an earlier complete-cloud version of GraspProg (4)
are spread round. The two GraspGen runs also resample the surface. We isolate the effect of rotation by
rescoring fixed candidates on the same points in Section~\ref{sec:probing}. \emph{(b)} A ladder made 1~m long. GraspGen's feasible grasps stop near 0.35~m from the centre, about the size
of the largest objects in its dataset; GraspProg's reach both ends. Both examples were chosen to show
the effect clearly.}
\label{fig:probe}
\end{figure*}

\subsection{GraspProg against GraspGen}
\label{sec:franka}

We use the released Franka model of GraspGen. Both methods receive the same point cloud, either
3,500 points sampled from the object's surface, centred and rotated at random, or a single view
rendered by GraspGen's own data pipeline. For a single view, GraspGen receives its usual 3,500
points including repeats. GraspProg receives the distinct points of the same view, the camera's
position and the angle subtended by one pixel. GraspGen has no input for calibration.

\textbf{GraspGen's validation objects.} On complete point clouds GraspProg is ahead,
0.743 against 0.688 ($+0.055 \pm 0.005$). GraspProg scores higher on 585 of the 786 objects,
GraspGen on 200, and the two tie on one (Fig.~\ref{fig:results}, panel~1).
Precision among the first ten candidates is 0.816 for GraspProg and 0.779 for GraspGen.

On single views the two are level, 0.601 against 0.594 ($+0.008 \pm 0.007$) on 658
views.\footnote{We run GraspGen without its optional outlier removal: on these sparse views it also
removes object points, and with it GraspGen scores 0.555 instead of 0.594. We leave out the 128 single
views in which GraspGen's data pipeline rendered the object more than 1~cm into or above the table;
on them GraspGen scores 0.115 and GraspProg 0.387.}
Precision among the first ten is also similar, 0.713 against 0.705. \app{views} gives the scores
separately for objects rendered alone and on a table.

\textbf{ACRONYM.} Neither method was trained or tuned on these 4,804 objects~\cite{eppner2021acronym}.
GraspGen's released model was trained on Objaverse, and the agents wrote and tuned the evaluated
GraspProg on Objaverse (\app{search}). GraspProg is ahead on complete point clouds,
0.734 against 0.662 ($+0.072 \pm 0.002$), and on the 4,802 available single views,
0.598 against 0.562 ($+0.035 \pm 0.002$).

The single-view advantage comes from the 3,758 views of the object alone. On the 1,044 views
with a table the two methods are level (\app{views}). Across all single views, precision among the
first ten candidates differs by only 0.005 (0.715 against 0.710). How much the advantage over
the full list matters to a robot depends on how far into the list it needs to search.

\textbf{FetchBench.} FetchBench~\cite{han2025fetchbench} asks a simulated Franka arm to fetch an object from a
cluttered shelf, table, basket or drawer, with motion planning and physics. Each method receives the segmented point cloud of
the target; the same reachability check and motion planner try its grasps in its own order, at most 100. The arm executes the first complete plan.
GraspProg fetches the object in 341 of 588 tasks (58.0\%) and GraspGen in 314 (53.4\%) ($+4.6 \pm 2.2$ points, just over two
standard errors). Of the 27 additional successes overall, 15 come from the 82 basket tasks.
GraspGen succeeds more often in drawers (\app{fetch}). The dataset's labelled grasps, run through the same pipeline, reach 69.7\%, so there is room left for
both.

\subsection{What probing GraspGen shows}
\label{sec:probing}

A score averaged over many objects can hide how a learned model behaves on particular inputs. Changing GraspGen's input
and reading its output, without training anything, shows two behaviours that its average score does not reveal
(Fig.~\ref{fig:probe}).

\begin{figure*}[t]
\centering
\includegraphics[width=\textwidth]{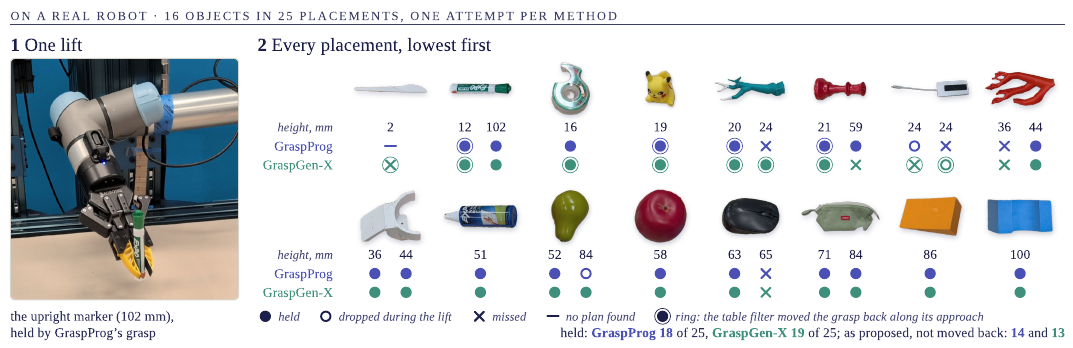}
\caption{\textbf{On a real robot GraspProg and GraspGen-X are level: 18 and 19 of 25 placements held.} Each of the 25 placements is shown with the outcome of one attempt by each method from the same camera capture.
A ring marks a grasp that the shared table filter moved back before execution. A dash marks the one
attempt for which the planner found no motion.}
\label{fig:robot}
\end{figure*}

\textbf{Its feasible grasps stop near the object's centre.} GraspGen's generator clamps positions,
which keeps the gripper's base near the centre of the input point cloud. The bound applies to each
coordinate of the base. We measure the centre of a grasp between the pads, 89~mm along the
approach direction from the base. The observed reach of a grasp therefore also depends on its orientation.

We first vary the length of a rod while keeping its diameter at 4~cm. The fingers can close across
the rod at the same width anywhere along its length. GraspGen places grasps along the full 0.6~m
rod. Extending the rod to 2~m leaves grasps along just 39\% of its length.

We randomly select 40 validation objects and enlarge each to 1~m on its longest side. The original grasp labels no longer
apply, so we use a geometric test. A candidate is feasible if the open gripper clears the mesh and
object surface lies between the pads. We count a surface point as reached if a feasible centre lies
within 5~cm. On the surface more than 0.35~m from the point cloud centre, GraspProg reaches 34\%
of the points and GraspGen 1.3\%, averaged over objects. The most distant feasible centres lie at
0.85~m and 0.37~m, respectively. Near the centre, the corresponding coverage is 16\% and 19\%.
The advantage is specific to the outer regions, illustrated by the ends of the ladder in
Fig.~\ref{fig:probe}b. The test establishes geometric reach. Whether a robot can lift an enlarged
object also depends on its mass, contact forces and the arm's motion.

\textbf{On symmetric objects its best grasps lean to one side.} Rotating a point cloud together with
its grasps changes nothing physically, yet it changes the scores of GraspGen's discriminator.
We take the 2,000 grasps proposed by GraspGen for an object and ask its discriminator to score them
again. In one condition we give it the same inputs. In the other we apply the same rotation to the
point cloud and to every candidate, preserving the pose of the gripper relative to the object.
Over all 787 validation objects, 95.8\% of the best 100 grasps remain in the best 100 when we repeat
the call. After a rotation, only 34.8\% remain. Changes to the ranking alone can therefore change
which grasps a motion planner sees first.

Does the change in rank have a spatial pattern? Consider a bottle with rotational symmetry about its
axis (Fig.~\ref{fig:probe}a). If the fingers can close on one side, a rotation about the axis gives
the same contact geometry on the other side. To measure whether one side is favoured, we project the
grasp centres onto a plane perpendicular to the axis. For their angles $\theta_j$ about the axis we compute
\begin{equation}
 R=\left\|\frac{1}{n}\sum_{j=1}^n
       (\cos\theta_j,\sin\theta_j)\right\|_2 .
\end{equation}
The vectors cancel for a uniform spread and give $R=1$ if every centre is at the same angle.
A small $R$ alone cannot distinguish a uniform spread from two equally populated opposite sides.

We select 58 approximately rotationally symmetric objects by their meshes (\app{probe}).
The successful labels have mean $R=0.085$. Averaging over two draws per object for GraspGen,
we obtain 0.092 over all 2,000
candidates, 0.121 for a random 100 and 0.410 for the highest-ranked 100. The last two sets have the
same size. Selecting by confidence concentrates the candidates on one side.

We also compared the two methods on the same inputs from the final validation run.
The mean was $R=0.321$ for GraspProg's first 100 and
$0.415$ for GraspGen's best 100 (difference \diff{-0.094}{0.036}). Both sets are more concentrated than
the labels. The earlier complete-cloud version shown in panel~4 gave $R=0.174$ (\app{probe}).

GraspGen encodes the object as a global feature vector and supplies the discriminator with the pose
in the input coordinate frame~\citep{murali2026graspgen}. The architecture allows the score to change
under a joint rotation. The experiment measures how much it changes for the released weights.
Averaging scores over 16 rotations reduces the concentration, yet changes the aggregate grasp score
by only about 0.01 (\app{probe}).

\subsection{A real robot}
\label{sec:robot}

A UR5e arm with a Robotiq 2F-85 gripper carrying long fingertips picked objects from a table, seen by one depth camera
from above. To run GraspProg on this gripper, we changed the gripper's dimensions and made the depth of each grasp depend on the width between the fingers. The long fingertips move forward
as they close. A fixed depth would place the contact at different points along the fingers on
narrow and wide objects. For GraspGen-X~\cite{han2026graspgenx} we supplied a description of the
same gripper with the fingertip extensions.

For 25 placements of 16 objects, GraspProg and GraspGen-X each received the same point cloud
and had one attempt per placement. We alternated which method ran first and reset the object by
hand to its marked position between attempts. An operator recorded whether the gripper still
held the object at the end of the lift.

A shared filter checked clearance from the table and the observed points. The motion planner,
cuRoboV2-Fast~\citep{sundaralingam2026curobov2fast}, tried the remaining candidates in rank order.
If no unmodified candidate yielded a plan, the filter could move a candidate back along its
approach to clear the table (\app{robot}). One placement yielded no plan for GraspProg. We count
that attempt as a failure.

Both methods held the object in 17 placements and both failed in five. GraspProg alone held the
object once and GraspGen-X alone twice. In total, GraspProg held the object in 18 placements and GraspGen-X in 19 ($-4 \pm 7$ points). The filter moved back 4 of GraspProg's grasps and 9 of GraspGen-X's; of the grasps run as proposed, 14 and 13 held. Within the noise of one session, the two are level (Fig.~\ref{fig:robot}).

Because the filter moved a grasp back only when planning had failed, the counts for grasps run
as proposed cannot tell us how either method would have done without the filter.
\app{hand} reports a separate simulation with a three-finger hand. That change of gripper
required a new contact search and separate tuning.

\subsection{Speed and cost}
\label{sec:speed}

GraspProg takes 0.98~s per object on one CPU thread with the inner loops compiled.
A GPU version takes 0.48~s. The median GraspGen request in our FetchBench runs took 0.49~s on
a GPU, and its released code requires one. We measured these times under different workloads
(\app{timing}).

GraspProg is 1,075 lines with about 140 tuned parameters, written by coding agents in about
4.8 million output tokens. We evaluated changes on CPUs. GraspGen has about 115 million parameters,
and its data generation and training took about 3,000 GPU-hours~\cite{murali2026graspgen}, which
includes generating the labels GraspProg was tuned on. We do not know the cost of training or serving
the coding model, so these figures cannot give a ratio of development costs.

\subsection{The second task: superquadric decomposition}
\label{sec:shape}

GraspProg can score well even if its parts miss a region that the gripper never uses. We return
to H1 with a task that measures how faithfully the parts fill the object. We compare SuperQProg
with SuperFlex~\cite{tavernini2026superflex}, the state-of-the-art learned decomposition into
superquadrics that may be tapered and bent, using its released models.

\textbf{SuperQProg} is separate from GraspProg. Its parts may taper and bend, whereas GraspProg
fits plain superquadrics to generate grasp candidates. We developed separate versions of SuperQProg
for complete and partial point clouds. The agents had access to training objects and saw renderings
of the decompositions during development (\app{search}).

SuperQProg estimates which locations in space lie inside the object. For complete point clouds
it fills the exterior of a grid and uses local tangent planes near the surface. For partial point clouds
it casts rays to estimate the extent of the hidden interior. It places boxes one at a time,
rewarding newly covered interior points and penalising empty space and overlap. Each box
initialises a superquadric. SuperQProg jointly refines the parts, adds parts for unexplained
surface points and removes parts whose contribution is small. \app{shape} describes the
refinements the agents made after inspecting the parts.

\textbf{Evaluation.} Intersection over union (IoU) is the volume shared by the predicted and reference solids
divided by the volume of their union. We use the same query points to evaluate both
methods. A collection of overlapping parts can have perfect IoU even if several parts describe
the same material. We also measure part overlap, the fraction of predicted
volume covered by more than one part. We use F-score and Chamfer distance to measure
how closely the predicted and reference surfaces agree (\app{shape}). These measures leave open
whether a person would divide the object into the same parts.

\begin{table}[t]
\centering
\caption{SuperQProg against SuperFlex}
\label{tab:shape}
\setlength{\tabcolsep}{5pt}
\begin{tabular}{@{}lcccc@{}}
\toprule
 & IoU $\uparrow$ & F-score $\uparrow$ & Part overlap $\downarrow$ & Chamfer $\downarrow$ \\
\midrule
\multicolumn{5}{@{}l}{\emph{Complete point clouds, ShapeNet test, 8,751 objects}} \\
SuperQProg & \textbf{0.843} & \textbf{0.514} & \textbf{0.028} & \textbf{0.0128} \\
SuperFlex & 0.718 & 0.371 & 0.076 & 0.0155 \\
\midrule
\multicolumn{5}{@{}l}{\emph{Partial point clouds, apartment furniture, 740 objects}} \\
SuperQProg & \textbf{0.609} & \textbf{0.267} & \textbf{0.038} & \textbf{0.0298} \\
SuperFlex (fine-tuned) & 0.560 & 0.180 & 0.094 & 0.0342 \\
\bottomrule
\end{tabular}
\end{table}

Both methods receive the same 4,096 points per object. On complete point clouds of the
ShapeNet~\cite{chang2015shapenet} test objects, SuperQProg's IoU is 0.843 against
0.718 for SuperFlex ($+0.125 \pm 0.001$, higher on 8,321 of 8,751 objects), with 5.8 parts against 5.6. On partial point clouds
of furniture from 20 test apartments in Aria Synthetic Environments~\cite{avetisyan2024scenescript}, against the SuperFlex model
fine-tuned on the training apartments, it is 0.609 against 0.560 ($+0.049 \pm 0.005$, higher on 514 of 740)
(Table~\ref{tab:shape}). For the apartments the input includes only the visible points, but the
reference includes the hidden side.

One way to cover more of the object would be to let the parts overlap more.
In fact, part overlap falls from 0.076 to 0.028 on ShapeNet and from 0.094 to 0.038 on the
apartment furniture. The surfaces also agree more closely with the reference on both tests.
\app{shape} reports the results for the other released SuperFlex models and the visual
comparisons we used to check the decompositions.

\raggedbottom
\section{Discussion}
\label{sec:discussion}

\textbf{What the results mean.} The results support H1 on both tasks and H2 on the transfer tests.
They give qualified support to H3. They do not show that programs are better
than learned methods; they show that agent-written programs are a strong baseline that learned methods must beat.

\textbf{H1.} On GraspGen's validation objects the clearest advantage comes when the whole
surface is available. On single views the two methods are level. On the decomposition task
SuperQProg is ahead with both complete and partial point clouds. These comparisons establish how
far the geometric methods go with the engineering effort a coding agent can put into them.
They cannot establish why the field moved to learned methods or how much a person could have
achieved with the same data and time.

Even on complete point clouds GraspGen scores higher on 200 of the 786 validation objects.
Could GraspProg have matched those scores by ranking its candidates differently?
Its score can never exceed the coverage of its entire list, even with perfect precision.
On 21 of the 200 objects that coverage is already below GraspGen's score.
GraspProg would have to return different candidates on at least these 21 objects.
The same test in the other direction rules out closing the gap by reordering GraspGen's list
on 186 of the 585 objects where GraspProg scores higher (\app{score}).

For the remaining objects the test is inconclusive. To understand which shapes pose a problem
for GraspProg, we would need to trace a missing grasp back through the program. Did the fitted
parts preserve the contact surface? If they did, did GraspProg sample a grasp there, and did
it survive the selection of candidates for the final list?

\textbf{H2.} On ACRONYM single views, precision among the first ten candidates is similar even though
GraspProg scores higher over the full list. In FetchBench, where a planner may try as many as
100 candidates, GraspProg succeeds in 27 more tasks. The trials on the real robot show how much
the rest of the system can intervene. In 13 of 49 executions the shared filter changed the proposed
pose. Only three placements gave a different outcome for the two methods. A larger study with
three attempts per method per placement and a judge blind to the method would help distinguish differences
between the grasp generators from variation between attempts.

\textbf{H3.} GraspProg reaches farther along enlarged objects. GraspGen clips the coordinates
of the gripper base relative to the input point cloud. Running GraspGen on overlapping crops
would move the centre of that window along the object and test how much of the lost reach it
restores. On symmetric objects both methods concentrate their best grasps on one side.
GraspProg does so less on average. Averaging GraspGen's scores over rotations reduced this
concentration with little change in the grasp score.

\begin{samepage}
\textbf{Limitations.} GraspProg's parameters were tuned on the training objects of GraspGen's
dataset; they carry over to ACRONYM and FetchBench, but a program tuned on one benchmark may carry assumptions about it.
The real-robot study is small: 25 placements in one session, one attempt per method.
The operator knew which method ran. Several placements use the same object, and several simulated
tasks share a scene. The standard errors do not account for correlations within objects or scenes.
The single-view comparison gives GraspProg camera calibration, and ACRONYM and FetchBench draw
on the same collection of objects.
\par\end{samepage}

The grasp a robot executes depends on which candidates it can reach and what changes it
can make to them. A useful comparison with GraspProg would therefore identify the grasps
a learned method finds that the program misses, then measure how often those grasps let the
robot complete a task it would otherwise fail.

\section*{Acknowledgments}
The authors used large language models to assist with drafting, editing, and checking references.
The authors take full responsibility for the content of this manuscript.

\AddToHookNext{shipout/after}{\balance}
\bibliographystyle{plainnat}
\bibliography{refs}
\clearpage
\nobalance
\onecolumn
\section*{Appendix}
\label{sec:appendix}
\setcounter{subsection}{0}
\renewcommand{\thesubsection}{\Alph{subsection}}
\renewcommand{\theHsubsection}{appendix.\Alph{subsection}}
\raggedbottom
\fontsize{9.5}{11.2}\selectfont
\renewcommand{\arraystretch}{1.00}

\subsection{Instructions and development data}
\label{app:search}

\lead{The initial Franka task}
We gave six coding agents an empty program, a gripper mesh, a definition of the part parameters
and an evaluator. We specified two functions. Given the gripper description and 3,500 surface points
in metres, with no normals or preferred up direction, the first function had to return at most 16
superquadrics. The second received the
parts, a description of the Franka gripper and a random seed. It had to return scored poses of the
open gripper. Only the sizes, exponents, orientations and centres of the parts could pass between
the two functions. The agents chose how to fit the parts, generate the candidates and rank them.
They worked on shared code and chose their own tasks.
We used Claude Opus~5.5 with high reasoning effort for the grasp programs and high or medium effort during
development of the decomposition programs.

\lead{Changes to the task}
We later added single views, supplied camera calibration and allowed the second function to use the
measured points to score candidates. The initial evaluator tested position and orientation for coverage.
The final evaluator uses position alone for coverage and still tests both for precision (\app{score}).

\lead{Accepting an edit}
The agents could reuse the development set as often as needed. The separate comparison of a proposed edit
with the shared program drew a new training sample for each comparison. Objects could recur across draws.
In the final single-view search we evaluated 1,000 single views and complete point clouds for 500 of those objects.
To accept a performance change, either the grasp score or precision among the first ten had to improve by
more than two paired standard errors. We allowed losses of at most 0.001 in grasp score or 0.010 in top-ten
precision on the other measure. The complete-cloud score had to stay within 0.01 of the reference program
or improve on it, with no increase in program errors. Edits that preserved outputs could also be accepted.
These criteria guided a sequence of adaptive decisions. The final evaluation used separate objects.

\begin{center}
\small
\captionof{table}{Object counts available during development and for evaluation}
\label{tab:splits}
\begin{tabular*}{0.97\textwidth}{@{\extracolsep{\fill}}llrrl@{}}
\toprule
Program & Source & Available to agents & Held out for checks & Evaluation list \\
\midrule
GraspProg, Franka & Objaverse & 5,274 & 1,892 & 787 validation objects\\
GraspProg, three fingers & MultiGripperGrasp & 230 & 50 & 57 test objects\\
SuperQProg, complete & ShapeNet & 30,661 & 4,371 & 8,751 test objects\\
SuperQProg, partial & Apartment furniture & 2,234 & 569 & 740 test objects\\
\bottomrule
\end{tabular*}
\end{center}

\lead{What was held out}
The team used checkpoint evaluations to monitor progress. The agents received training examples and
training scores. An exploratory project had previously used ACRONYM objects. We discarded that program
and started the evaluated GraspProg from an empty repository with new agents on Objaverse. We kept
the resulting Franka program fixed for ACRONYM and FetchBench. For SuperQProg the team also monitored
a fixed subset of 875 ShapeNet test objects during development. The full ShapeNet result includes those objects.
The apartment split separates whole apartments, with 60 for development, 20 for checks and 20 for testing.

\subsection{Parameters of the Franka program}
\label{app:parameters}

The table groups the principal parameters by the decision they control. The gripper constrains the
opening. Labelled grasps supply a reference depth. The evaluation fixes the repeat tolerance and
list length. The agents adjusted the other settings using the development data. The weights apply
to features with different scales, so their magnitudes alone do not measure their contribution.

\begin{center}
\small
\captionof{table}{GraspProg settings for a Franka parallel-jaw gripper}
\label{tab:settings}
\begin{tabular*}{0.97\textwidth}{@{\extracolsep{\fill}}ll@{}}
\toprule
Operation & Setting\\
\midrule
Remove a strip of table points & Depth change of 12~mm, points within 1~mm of the plane\\
Extrude the visible surface & Back plane 15\% of the observed depth range past the deepest point\\
Shorten columns at the boundary & Depth at most 2.8 times distance to the outline, up to 4,000 points\\
Set grid resolution & Largest of twice the point spacing, 1\% of object size and 2~mm\\
Fit and split & Outside residual weight 2, robust scale 3~mm inside, up to 16 parts\\
Sample the part surfaces & Nominal spacing 4~mm, adjusted for the size of the object\\
Search across the closing direction & Material width below 78~mm for an 80~mm opening\\
Position and check the hand & Nominal depth 82~mm, collision hull margin 4~mm\\
Check the finger pads & At least three samples between the pads\\
\midrule
Antipodality, relative width, finger clearance & $+3$, $-1.5$, $+1.5$\\
Contact length, closing along long axis, centre distance & $+0.75$, $-0.25$, $-0.25$\\
Neighbour counts in pose and position & $+0.30$, $+0.15$ on log counts with one added\\
Contact patch size and extent & $+0.75$, $+0.50$ on percentile ranks\\
Observed points swept by pads & $+0.45$ on log count with one added\\
Observed contact support & $+1.5$ for a single view, $+6$ for a complete point cloud\\
Observed clearance from hand and fingers & $+2$ up to 10~mm, $+0.5$ up to 5~mm\\
Occluded fingers, occluded hand, camera-side approach & $-0.5$, $-1$, $+0.125$\\
Suppress repeats and diversify & 2~mm and $2^\circ$, first 700 by score, at most 2,000 returned\\
\bottomrule
\end{tabular*}
\end{center}

\clearpage
\subsection{Precision, coverage and the grasp score}
\label{app:score}

We sort by descending score, preserving input order on ties. A valid pose is finite with a proper rotation.
We measure distances between gripper bases and take the smaller rotation angle over both finger assignments.
Of the labels within 2~cm and $30^\circ$, we choose the closest in position, breaking ties by label index.
A grasp is good if the match succeeds, the pose is valid and collision-free, and no higher-ranked pose
lies within 2~mm and $2^\circ$. Let $g_i$ indicate a good grasp at rank $i$, $S$ denote the successful labels,
$B_k$ the valid collision-free poses among the first $k$ and $t$ the base position.
\begin{equation}
 P_k=\frac{1}{k}\sum_{i=1}^k g_i,\qquad
 C_k=\frac{1}{|S|}\sum_{s\in S}\mathbf{1}\{\exists\, b\in B_k:\,\|t_b-t_s\|_2\leq 0.02\,\mathrm{m}\},
 \qquad A=\sum_{k=1}^{K}P_k(C_k-C_{k-1}).
\end{equation}
Here $C_0=0$ and $K$ is the number returned, capped at 2,000. Missing ranks count as failures for precision
at ten. An empty list scores zero. For $n$ paired differences $d_i$ with sample standard deviation $s_d$,
we report $\bar d\pm s_d/\sqrt n$.

\lead{Sensitivity to the coverage rule}
Counting collisions towards coverage as in GraspGen gives differences of \diff{+0.044}{0.005}
on the 786 complete clouds and \diff{+0.004}{0.008} on the 658 primary views, with the same conclusions.

\lead{What reordering the returned grasps can change}
Since $P_k\leq 1$ and coverage never decreases, $A\leq\sum_{k=1}^K(C_k-C_{k-1})=C_K$.
Reordering a fixed list leaves $C_K$ unchanged. We compare each method's $C_K$ with the other's observed $A$
before rounding. In eight of the 21 cases where GraspProg's coverage falls short, it returned fewer than
2,000 grasps. Selecting a different subset of candidates can change $C_K$ even with the same fitted parts.

\subsection{Rendered views and input checks}
\label{app:views}

One of 787 validation objects lacks a stored view. We use the other 786 in both comparisons.
For objects rendered on a table we measure the absolute offset of the lowest mesh point from the plane.
Excluding offsets above 10~mm removes 128 views. The remaining 17 offsets above 2~mm account for
most of the small residual difference. The one failed GraspProg run scores zero.

\begin{center}
\small
\captionof{table}{Single-view grasp scores by rendering condition. Rows above the subtotal include all primary views.}
\label{tab:views}
\begin{tabular*}{0.94\textwidth}{@{\extracolsep{\fill}}lrrrr@{}}
\toprule
Input & Objects & GraspProg & GraspGen & Difference $\pm$ standard error\\
\midrule
Validation, object alone & 566 & 0.600 & 0.601 & \diff{0.000}{0.007}\\
Validation, offset at most 2~mm & 75 & 0.601 & 0.608 & \diff{-0.007}{0.027}\\
Validation, offset above 2 and at most 10~mm & 17 & 0.629 & 0.295 & \diff{+0.334}{0.092}\\
\midrule
Validation, primary views & 658 & 0.601 & 0.594 & \diff{+0.008}{0.007}\\
Validation, offset above 10~mm & 128 & 0.387 & 0.115 & \diff{+0.272}{0.030}\\
Validation, all views & 786 & 0.566 & 0.516 & \diff{+0.051}{0.009}\\
\midrule
ACRONYM, object alone & 3,758 & 0.622 & 0.577 & \diff{+0.045}{0.003}\\
ACRONYM, on a table & 1,044 & 0.511 & 0.511 & \diff{0.000}{0.005}\\
ACRONYM, all rendered views & 4,802 & 0.598 & 0.562 & \diff{+0.035}{0.002}\\
\bottomrule
\end{tabular*}
\end{center}

For two missing ACRONYM views the loader returned a complete cloud to both methods. Including them gives
0.5974 and 0.5621 on 4,804 inputs. Fig.~\ref{fig:results} and Table~\ref{tab:views} use the 4,802 actual
renders for single views. All 4,804 objects enter the complete-cloud comparison.

\subsection{FetchBench planning protocol}
\label{app:fetch}

We ran each method once on all 588 tasks in the 98 scenes that loaded for both methods. Two scenes
were unavailable. Inverse kinematics must give collision-free arm configurations before and at the grasp,
excluding the target at the grasp pose. The planner tries up to 100 survivors in order. For the labelled
comparison we start with up to 2,000 distinct grasps in random order and apply the same checks and limit.
Our shared pipeline uses the segmented target in place of the default scene-level prediction.

\begin{center}
\small
\captionof{table}{FetchBench success by location. Differences are in percentage points.}
\label{tab:fetch}
\begin{tabular*}{0.94\textwidth}{@{\extracolsep{\fill}}lrrrrr@{}}
\toprule
Location & Tasks & GraspProg & GraspGen & Difference & Labelled grasps\\
\midrule
Shelf & 273 & 55.3\% & 50.9\% & \diff{+4.4}{3.1} & 59.3\%\\
Table & 146 & 61.6\% & 59.6\% & \diff{+2.1}{4.4} & 84.2\%\\
Basket & 82 & 56.1\% & 37.8\% & \diff{+18.3}{6.3} & 72.0\%\\
Drawer & 87 & 62.1\% & 65.5\% & \diff{-3.4}{5.5} & 75.9\%\\
\midrule
All & 588 & 58.0\% & 53.4\% & \diff{+4.6}{2.2} & 69.7\%\\
\bottomrule
\end{tabular*}
\end{center}

\clearpage
\subsection{Controls for the rotation and scale probes}
\label{app:probe}

\lead{Rescoring the same poses}
For each of the 787 complete validation point clouds we rescore the original poses with the same
input and under three random joint rotations. Table~\ref{tab:turn} gives the mean absolute change
in the discriminator's logit (its score before conversion to a probability), Spearman's rank
correlation and the fraction retained in the best 100. We repeat the test on labelled grasps.

\begin{center}
\small
\captionof{table}{Stability of GraspGen scores under a change of coordinate frame}
\label{tab:turn}
\begin{tabular*}{0.86\textwidth}{@{\extracolsep{\fill}}lrr@{}}
\toprule
Measure & Unchanged input & Joint rotation\\
\midrule
Mean absolute logit change, generated poses & 0.033 & 0.541\\
Rank correlation, generated poses & 0.999 & 0.843\\
Fraction retained in the best 100, generated poses & 95.8\% & 34.8\%\\
Mean absolute logit change, labelled poses & 0.032 & 0.552\\
Fraction retained in the best 100, labelled poses & 96.4\% & 41.2\%\\
\bottomrule
\end{tabular*}
\end{center}

\lead{Selecting symmetric objects}
We sample 20,000 reference points uniformly by area from each mesh and use 2,000 of them to test
rotations of $45^\circ$, $60^\circ$, $90^\circ$, $120^\circ$ and $180^\circ$ about an axis through the surface
centroid. We search the principal axes and the object coordinate axes, then refine the best direction.
Let $r$ be the 95th percentile of distances to the axis. Relative to the unrotated sample, the mean
nearest-surface distance may increase by at most $0.015r$ and the fraction farther than $0.1r$ from
the reference by at most 0.02 at every angle. The test selects 58 objects without consulting the grasp
predictions. For $R$ we take the grasp centre 90~mm along the approach from the base and omit centres
within $0.1r$ of the axis, where a small displacement can change the angle substantially.

\lead{Concentration and direction}
The comparison of all candidates, 100 random candidates and the best 100 uses two independent draws of
the complete point cloud per object. To compare directions in the object frame we take the cosine
between the two mean directions. For GraspGen the mean cosine is \diff{0.82}{0.06} on an identical
repeat and \diff{-0.10}{0.07} on rotating the same points. In a separate control the share of good
grasps on the favoured half differs from the opposite half by \diff{+0.004}{0.008}. Averaging the
discriminator over 16 orientations reduced $R$ from 0.41 to 0.33 in an earlier experiment. We use
that experiment only for the within-run change in score because the evaluation rule subsequently changed.

\lead{Which version of GraspProg}
Panel~4 of Fig.~\ref{fig:probe} uses the earlier complete-cloud program. The last two rows of
Table~\ref{tab:concentration} use the archived poses of the final GraspProg and GraspGen on identical
validation inputs. We verified that these poses reproduce the recorded grasp score and precision at ten
for each method on all 58 objects. The input draws also differ across versions, so we cannot attribute
the difference in $R$ to any particular edit.

\begin{center}
\small
\captionof{table}{Angular concentration on 58 objects. We average the draws for each object first.}
\label{tab:concentration}
\begin{tabular*}{0.90\textwidth}{@{\extracolsep{\fill}}llrr@{}}
\toprule
Comparison & Candidates & Draws per object & Mean $R$ $\pm$ standard error\\
\midrule
Reference & All successful labels & --- & \diff{0.085}{0.018}\\
Ranking & GraspGen, all 2,000 & 2 & \diff{0.092}{0.009}\\
 & GraspGen, random 100 & 2 & \diff{0.121}{0.008}\\
 & GraspGen, best 100 & 2 & \diff{0.410}{0.021}\\
Earlier version & GraspProg, first 100 & 4 & \diff{0.174}{0.018}\\
\midrule
Final validation inputs & GraspProg, first 100 & 1 & \diff{0.321}{0.035}\\
 & GraspGen, best 100 & 1 & \diff{0.415}{0.027}\\
\bottomrule
\end{tabular*}
\end{center}

\lead{Position clipping and the rod test}
The Franka generator scales translations by 3.27 and clips denoised values to $[-1,1]$.
The resulting bound of $1/3.27\approx0.306$~m per coordinate applies to the base. The longest
bounding-box side among 1,000 training and 787 validation objects was 0.35~m. Table~\ref{tab:rod}
counts 5~cm intervals containing a grasp centre within 3~cm of the rod axis, with two calls
per length. Along a diagonal of the cube defined by the bound, the farthest centre on the
2~m rod reaches 0.39~m.

\begin{center}
\small
\captionof{table}{GraspGen on rods aligned with a coordinate axis}
\label{tab:rod}
\begin{tabular*}{0.86\textwidth}{@{\extracolsep{\fill}}lrrrrrr@{}}
\toprule
Rod length (m) & 0.2 & 0.4 & 0.6 & 0.8 & 1.2 & 2.0\\
\midrule
Farthest centre along rod (m) & 0.11 & 0.21 & 0.28 & 0.31 & 0.34 & 0.36\\
Fraction of intervals reached & 100\% & 100\% & 100\% & 81\% & 58\% & 39\%\\
\bottomrule
\end{tabular*}
\end{center}

\lead{Enlarged objects}
For each object at its original size and scaled to 0.6 and 1~m we draw 3,500 surface points and
a random orientation. Both methods see the same input once. With the original gripper, feasibility
requires an open hand clear of the mesh and at least eight samples between the pads at a density
of four per square centimetre. The grasp centre lies 89~mm along the approach. At 0.6~m, 12 objects
extend beyond 0.35~m. GraspProg reaches 80\% of that outer surface and GraspGen 13\%.
At 1~m, GraspProg reaches more of the outer surface on 38 objects, with two ties.

\clearpage
\subsection{Physical robot trials}
\label{app:robot}

\lead{Capture and planning}
An operator selected the object with a click in the camera image. A segmentation model isolated it
and we retained up to 2,000 depth points for both methods. Each returned 2,000 candidates. For
GraspGen-X we followed the model's Robotiq 2F-85 gripper description and incorporated the fingertip
extensions. Both methods used the same measured table and the same collision checks for the open hand
and closing fingers. The planner processed candidates in batches of 40 and selected the first with
a complete approach, insertion and lift. If none succeeded, we reconsidered candidates obstructed
by the table, moving the gripper back in 2~mm increments up to 40~mm.

\lead{Outcomes}
The operator recorded a hold if the object remained in the gripper through the lift, a drop if the
gripper lost it during the lift, and a miss if the fingers closed without holding it. No plan means
that the robot made no motion. Table~\ref{tab:lifts} follows the order of the trials. GraspProg
ran first on 13 placements, holding eight, and second on 12, holding ten. GraspGen-X held nine
when first and ten when second. We made no further attempts after a failure.

\begin{center}
\small
\captionof{table}{All 25 paired attempts. A number in parentheses gives the distance moved back in millimetres.}
\label{tab:lifts}
\begin{tabular*}{0.88\textwidth}{@{\extracolsep{\fill}}rlll@{}}
\toprule
Placement & Object and pose & GraspProg & GraspGen-X\\
\midrule
1 & Marker, lying flat & Held (28) & Held (18)\\
2 & Marker, upright & Held & Held\\
3 & Pouch, upright & Held & Held\\
4 & Pouch, lying flat & Held & Held\\
5 & Pear, upright & Dropped & Held\\
6 & Pear, lying flat & Held & Held\\
7 & USB adapter & Dropped & Missed (22)\\
8 & USB adapter, cable removed & Missed & Dropped (14)\\
9 & Camera mount, first pose & Held & Held\\
10 & Camera mount, second pose & Held & Held\\
11 & Red printed part, first pose & Missed & Missed\\
12 & Red printed part, second pose & Held & Held\\
13 & Green printed part, first pose & Missed & Held (24)\\
14 & Green printed part, second pose & Held (16) & Held (32)\\
15 & Toy figure & Held (14) & Held (30)\\
16 & Knife & No plan & Missed (16)\\
17 & Mouse, first pose & Missed & Missed\\
18 & Mouse, second pose & Held & Held\\
19 & Tape roll & Held & Held (14)\\
20 & Cleaner bottle & Held & Held\\
21 & Apple & Held & Held\\
22 & Triangle & Held & Held\\
23 & Chess piece, first pose & Held (18) & Held (26)\\
24 & Chess piece, second pose & Held & Missed\\
25 & U-shaped block & Held & Held\\
\midrule
& Held through the lift & 18 & 19\\
& Held with the original pose & 14 & 13\\
\bottomrule
\end{tabular*}
\end{center}

\subsection{Three-finger simulation}
\label{app:hand}

The Robotiq 3-Finger hand requires a different contact search. We asked agents to adapt an earlier
version of GraspProg using the training objects of MultiGripperGrasp~\citep{casas2024multigrippergrasp}.
We evaluate this separately tuned program in simulation, independently of the 2F-85 trials.

The three-finger program receives 3,500 points and no camera pose. It grows the fitted parts by
2~mm for a complete point cloud or 4~mm for a single view. It generates two families of candidates.
In one, the fingers close along a surface normal. In the other, the hand approaches along the inward
normal and closes across the narrowest span. The open hand moves along the approach until a link
meets the part samples and then backs off 2~mm. The program also considers poses 3, 6 and 9~cm
farther back. It returns ranked base poses. The simulator controls the finger joints.

For each of 57 test objects we test the first 50 candidates on a complete point cloud and on a single
view, giving 5,700 poses per method.
We count a collision of the open hand with the mesh as a failure and run the remaining poses in
the MultiGripperGrasp pose-only test in Isaac Sim 2023.1.1. The hand requires a joint speed limit of
15~rad/s in our setup. With the original setting none of the replayed grasps held.
With the change, two runs of a given grasp agree about 95\% of the time, but replay reproduces
only 79--83\% of the recorded outcomes. We treat the comparison as supporting evidence.

GraspProg holds the object in 75.7\% of attempts and GraspGen-X in 75.8\%
(\diff{-0.2}{1.5} percentage points). We average the binary outcomes per object before computing
the paired difference and its uncertainty. On the separate 50-object checkpoint set the
holding rates are 64.8\% for GraspProg and 68.5\% for GraspGen-X (\diff{-3.8}{2.8} percentage points).

\clearpage
\subsection{SuperQProg implementation and evaluation}
\label{app:shape}

\lead{Fitting a compact set of parts}
SuperQProg labels locations inside and outside the object from the input points.
It searches for boxes that cover interior samples, charging for exterior samples and samples already
covered by another box. A second search increases the penalty for covering empty space if the first
fit bridges an opening. During joint refinement a smooth approximation to IoU rewards volume coverage,
a surface term attracts the boundary to the observations and an overlap term penalises redundant parts.
The program adds parts near points far from any existing surface, then prunes them using a cost that
combines IoU, surface distance and part count. Both versions return at most 16 parts.

\begin{center}
\small
\captionof{table}{Refinements developed by inspecting decompositions of training objects}
\label{tab:refine}
\begin{tabular*}{0.97\textwidth}{@{\extracolsep{\fill}}p{0.26\textwidth}p{0.67\textwidth}@{}}
\toprule
Observed geometry & Change to the decomposition\\
\midrule
\multicolumn{2}{@{}l}{\emph{Complete point clouds}}\\
A part narrows along its length & Try tapering along each local axis and retain the better fit.\\
Thin ends extend beyond the data & Trim parts that project past the points assigned to them.\\
Several parts cover one surface & Merge adjacent pieces into one compact part or a bent panel.\\
A support stops short of a joint & Extend the support if observations span the gap.\\
A thin structure has little volume & Fit a rod along an unexplained line or arc of surface points.\\
\midrule
\multicolumn{2}{@{}l}{\emph{Partial point clouds}}\\
Only the upper surface is visible & Fill columns beneath stepped horizontal surfaces.\\
The interior is hidden & Use horizontal rays to identify space enclosed by visible surfaces.\\
A circular rim surrounds a cavity & Form the wall from bent slabs or conical segments around the opening.\\
A shelf has repeated flat layers & Introduce boards along the layers, leaving space between them.\\
A fitted rod is too thick & Restrict its thickness to the spread of observed points.\\
\bottomrule
\end{tabular*}
\end{center}

\lead{Inputs and measures}
For ShapeNet we use the released point samples in the original dataset frame.
For the apartments both methods receive the same 4,096 observed points. SuperQProg centres and scales
the points and applies a fixed rotation per object about the vertical. SuperFlex uses the original
orientation. We transform predictions back for scoring. Removing the rotation gives mean IoU 0.6095
for SuperQProg, compared with 0.6094 with the rotation.

We evaluate occupancy on 100,000 labelled query points per object. For surface distance we average
the two directed means of nearest-neighbour distances between samples from the predicted and reference
surfaces. The F-score is the harmonic mean of the two fractions of nearest neighbours within 0.01
in the evaluation frame. On ShapeNet the longest side has unit length. In the apartments distances
are in metres and the threshold is 1~cm. The reference covers the entire object in both cases.

\begin{center}
\small
\captionof{table}{Volume, surface and part measures. Higher IoU and F-score and lower overlap and distance are preferable.}
\label{tab:shapefull}
\begin{tabular*}{0.94\textwidth}{@{\extracolsep{\fill}}lrrrrr@{}}
\toprule
Method & IoU & F-score & Part overlap & Chamfer distance & Parts\\
\midrule
\multicolumn{6}{@{}l}{\emph{Complete ShapeNet point clouds}}\\
SuperQProg & 0.843 & 0.514 & 0.028 & 0.0128 & 5.84\\
SuperFlex, deformable & 0.718 & 0.371 & 0.076 & 0.0155 & 5.64\\
SuperFlex, plain & 0.709 & 0.354 & 0.072 & 0.0161 & 6.05\\
\midrule
\multicolumn{6}{@{}l}{\emph{Partial point clouds of apartment furniture}}\\
SuperQProg & 0.609 & 0.267 & 0.038 & 0.0298 & 5.50\\
SuperFlex, fine-tuned & 0.560 & 0.180 & 0.094 & 0.0342 & 5.14\\
SuperFlex, unsupervised variant & 0.564 & 0.163 & 0.040 & 0.0377 & 4.23\\
\bottomrule
\end{tabular*}
\end{center}

\lead{Visual checks}
An agent in a fresh session saw the object and unlabelled renderings of the competing decompositions
in random order. Two sets of 24 ShapeNet examples gave 17 preferences for SuperQProg against three
for SuperFlex and 14 against eight, with the remaining comparisons tied. On 24 apartment checkpoint
objects the counts were 14, six and four ties. A further five hours of agent work on the apartment
program raised test IoU by 0.004 but reduced F-score by 0.004. The judge tied the two versions on
20 of 24 examples. We report the earlier, shorter program. These are small automated comparisons.
The judges used the same model family as the coding agents, and judgements varied with the instructions
and choice of examples. We have no human preference study.

\subsection{Timing conditions}
\label{app:timing}

We timed the Franka program on two sets of 400 training objects on a shared machine. With eight objects
in parallel and one CPU thread per object the original implementation took about 5.6~s per object.
The compiled version returned identical poses and scores on all 800 objects. The GPU version processed
one object at a time and changed the mean grasp score by about $-0.0001$.
The GraspGen median comes from 11,258 server requests during FetchBench runs.
For decomposition, the evaluated SuperQProg implementations used on average 6.40 CPU seconds per
complete object and 4.94 per partial object. A measured SuperFlex forward pass took about 8~ms on a GPU.
That measurement excludes input preparation and output processing.

\end{document}